\documentclass{article}

\PassOptionsToPackage{numbers, compress}{natbib}

\usepackage[dblblindworkshop, final]{neurips_2026}

\workshoptitle{Physical Understanding for Decision-Making: Bridging Foundation Models and Reliable Agents}

\usepackage[utf8]{inputenc} 
\usepackage[T1]{fontenc}    
\usepackage{hyperref}       
\usepackage{url}            
\usepackage{booktabs}       
\usepackage{amsfonts}       
\usepackage{nicefrac}       
\usepackage{microtype}      
\usepackage{xcolor}         

\usepackage{layouts}

\usepackage{amsmath}
\usepackage{amssymb}
\usepackage{dsfont}
\usepackage[dvipsnames]{xcolor}		
\usepackage{algorithm}
\usepackage{algpseudocode}
\usepackage{subcaption}
\usepackage{tikz}
\usetikzlibrary{decorations.pathreplacing, decorations.pathmorphing, positioning, shapes, arrows.meta, intersections, patterns}
\tikzset{>={Latex[length=1.5mm, width=1mm]}}

\renewcommand{\a}{\boldsymbol{a}}

\newcommand{\f}{\boldsymbol{f}}
\newcommand{\g}{\boldsymbol{g}}

\newcommand{\m}{\boldsymbol{m}}
\newcommand{\n}{\boldsymbol{n}}

\renewcommand{\v}{\boldsymbol{v}}

\newcommand{\x}{\boldsymbol{x}}

\newcommand{\thetabf}{\boldsymbol{\theta}}

\title{Deformable Fabric State Estimation for Composite Forming via Physics-Informed Data Assimilation}

\author{%
    Joel Janek Dabrowski$^\dagger$ \\
    Technology, CSIRO \\
    Dutton Park, 4102, QLD, Australia. \\
    \texttt{Joel.Dabrowski@csiro.au} \\
    \AND
    Harry Bowman \\
    Technology, CSIRO \\
    Pullenvale, 4069, QLD, Australia. \\
    \texttt{Harry.Bowman@csiro.au} \\
    \AND
    Reena Kapoor \\
    Technology, CSIRO \\
    Clayton, 3168, VIC, Australia. \\
    \texttt{Reena.Kapoor@csiro.au} \\
    \AND
    Thevindu Weerasuriya \\
    Technology, CSIRO \\
    Pullenvale, 4069, QLD, Australia. \\
    \texttt{Thevindu.Weerasuriya@csiro.au} \\
    \AND
    Josh Pinskier \\
    Technology, CSIRO \\
    Pullenvale, 4069, QLD, Australia. \\
    \texttt{Josh.Pinskier@csiro.au} \\
}

\author{%
  Joel Janek Dabrowski$^\dagger$, 
  Harry Bowman, 
  Reena Kapoor, 
  Thevindu Weerasuriya, 
  Josh Pinskier \\
  Technology, CSIRO \\
  Australia \\
  \texttt{\{firstname.lastname\}@csiro.au}
}

\begin{document}

\maketitle

\begin{abstract}
    Accurate state estimation of deformable materials remains challenging due to model uncertainty, contact interactions, and limited observational data. We apply a physics-informed neural network for state estimation in fabric-forming processes. Carbon-fibre fabric is modelled as a mesh of damped springs with frictional contact against a rigid tool over continuous-time. The approach is experimentally validated on a hemispherical tool and a fabric with a 15-by-15 grid of tracked markers by 3D vision. Sparse marker observations are assimilated during training, and performance is evaluated on held-out marker locations. In a ten-fold cross validation, the approach reduces prediction errors at unseen locations by 81.6\% compared to the physics baseline. Furthermore, we show how accuracy increases with increasing assimilation data and how severe sparsity is handled. Our results demonstrate that physics-informed learning with data assimilation can reconstruct full-field deformable-system states from limited observations, providing a pathway toward digital twins and decision-making for composite manufacturing processes.
\end{abstract}


\section{Introduction}

Composite forming involves fitting carbon-fibre fabric over rigid tools (moulds) prior to resin infusion or curing. The goal is to closely fit the fabric to the tool without defects such as wrinkles. An accurate full-field estimate of the fabric state is important, but difficult to obtain. For example, optical imaging of carbon-fibre is challenging due to its reflective and texture properties \cite{li2025assessing}. Alternatively, physics-based fabric models such as finite-element and mass-spring models have been widely used \cite{sun2022dry, boisse2021analysis, krogh2025will,boubaker2007discrete}. However, their predictive accuracy is often limited by uncertainty in material properties, friction conditions, and boundary constraints \cite{dong2000solid}. Machine learning-based fabric models do exist \cite{bertiche2022neural,pfaff2020learning,bertiche2020pbns,patel2020tailornet}, but without physics insight, they require large amounts of training data.

Physics-Informed Neural Networks (PINNs) provide a framework embedding governing equations directly into a neural network's training process \cite{raissi2019physics}. Recent work has demonstrated the potential of PINNs for data assimilation, where sparse measurements are incorporated to improve state estimation while preserving physical consistency \cite{wang2024pinnray,caforio2025physics,dabrowski2023bayesian}. PINNs have been applied to model structural mechanics of \textit{cured} composites \cite{khalid2025physics}, but to our knowledge they have not been applied to model carbon-fibre fabric in a forming process or fabric modelling in general. Fabric modelling is particularly challenging due to contact interactions, friction, non-linearity, and stiff dynamics; all of which are known to pose significant challenges for both numerical simulation and optimisation \cite{stuyck2022cloth}.

Our contribution is the demonstration of the PINN framework applied to reconstruct the full-field state of a deformable fabric from sparse observations while enforcing physically consistent dynamics.
The approach overcomes the carbon-fibre imaging challenges by tracking a grid of markers on the carbon-fibre with a 3D vision system. The physics-based modelling challenges are overcome by assimilating the sparse marker measurements into a physics model via the PINN framework.

Our approach is demonstrated on experimental data obtained from a hemisphere-forming process monitored with a 3D vision system. We show that assimilating sparse measurements reduces the mean prediction error from 8.31 mm to 1.53 mm and that the approach is robust to severe sparsity.
\section{The Mass-Spring Fabric Model}


%
\begin{figure}[!t]
    \centering
    \begin{subfigure}[t]{0.28\textwidth}
        \centering

\def\horisep{15pt}
\def\vertsep{15pt}

\begin{tikzpicture}[draw=black!50, thick]
    \begin{tiny}
        \tikzstyle{circNode}=[circle, draw=black!80, fill=black!50, inner sep=1pt, minimum width=5pt]
        \tikzstyle{dashRect}=[rectangle, dashed, draw=black!30]
        \tikzstyle{rectNode}=[rectangle, draw=black!50]
        
        \filldraw[draw=none, fill=black!10] (0*\horisep, 0*\vertsep) -- (3*\horisep, 0*\vertsep) -- (3*\horisep, 3*\vertsep) -- (0*\horisep, 3*\vertsep);
        
        \node[circNode] (p00) at (0*\horisep, 0*\vertsep) {};
        \node[circNode] (p01) at (0*\horisep, 1*\vertsep) {};
        \node[circNode] (p02) at (0*\horisep, 2*\vertsep) {};
        \node[circNode] (p03) at (0*\horisep, 3*\vertsep) {};
        \node[circNode] (p10) at (1*\horisep, 0*\vertsep) {};
        \node[circNode] (p11) at (1*\horisep, 1*\vertsep) {};
        \node[circNode] (p12) at (1*\horisep, 2*\vertsep) {};
        \node[circNode] (p13) at (1*\horisep, 3*\vertsep) {};
        \node[circNode] (p20) at (2*\horisep, 0*\vertsep) {};
        \node[circNode] (p21) at (2*\horisep, 1*\vertsep) {};
        \node[circNode] (p22) at (2*\horisep, 2*\vertsep) {};
        \node[circNode] (p23) at (2*\horisep, 3*\vertsep) {};
        \node[circNode] (p30) at (3*\horisep, 0*\vertsep) {};
        \node[circNode] (p31) at (3*\horisep, 1*\vertsep) {};
        \node[circNode] (p32) at (3*\horisep, 2*\vertsep) {};
        \node[circNode] (p33) at (3*\horisep, 3*\vertsep) {};
        
        \draw[draw=BrickRed] (p00) -- (p01);
        \draw[draw=BrickRed] (p01) -- (p02);
        \draw[draw=BrickRed] (p02) -- (p03);
        \draw[draw=BrickRed] (p10) -- (p11);
        \draw[draw=BrickRed] (p11) -- (p12);
        \draw[draw=BrickRed] (p12) -- (p13);
        \draw[draw=BrickRed] (p20) -- (p21);
        \draw[draw=BrickRed] (p21) -- (p22);
        \draw[draw=BrickRed] (p22) -- (p23);
        \draw[draw=BrickRed] (p30) -- (p31);
        \draw[draw=BrickRed] (p31) -- (p32);
        \draw[draw=BrickRed] (p32) -- (p33);

        \draw[draw=BrickRed] (p00) -- (p10);
        \draw[draw=BrickRed] (p01) -- (p11);
        \draw[draw=BrickRed] (p02) -- (p12);
        \draw[draw=BrickRed] (p03) -- (p13);
        \draw[draw=BrickRed] (p10) -- (p20);
        \draw[draw=BrickRed] (p11) -- (p21);
        \draw[draw=BrickRed] (p12) -- (p22);
        \draw[draw=BrickRed] (p13) -- (p23);
        \draw[draw=BrickRed] (p20) -- (p30);
        \draw[draw=BrickRed] (p21) -- (p31);
        \draw[draw=BrickRed] (p22) -- (p32);
        \draw[draw=BrickRed] (p23) -- (p33);
        
        \draw[draw=ForestGreen] (p00) -- (p11);
        \draw[draw=ForestGreen] (p10) -- (p21);
        \draw[draw=ForestGreen] (p20) -- (p31);
        \draw[draw=ForestGreen] (p01) -- (p12);
        \draw[draw=ForestGreen] (p11) -- (p22);
        \draw[draw=ForestGreen] (p21) -- (p32);
        \draw[draw=ForestGreen] (p02) -- (p13);
        \draw[draw=ForestGreen] (p12) -- (p23);
        \draw[draw=ForestGreen] (p22) -- (p33);
        
        \draw[draw=ForestGreen] (p01) -- (p10);
        \draw[draw=ForestGreen] (p02) -- (p11);
        \draw[draw=ForestGreen] (p03) -- (p12);
        \draw[draw=ForestGreen] (p11) -- (p20);
        \draw[draw=ForestGreen] (p12) -- (p21);
        \draw[draw=ForestGreen] (p13) -- (p22);
        \draw[draw=ForestGreen] (p21) -- (p30);
        \draw[draw=ForestGreen] (p22) -- (p31);
        \draw[draw=ForestGreen] (p23) -- (p32);
        
        \draw[draw=CornflowerBlue] (p00) to [out=120,in=240, looseness=1](p02);
        \draw[draw=CornflowerBlue] (p10) to [out=120,in=240, looseness=1](p12);
        \draw[draw=CornflowerBlue] (p20) to [out=120,in=240, looseness=1](p22);
        \draw[draw=CornflowerBlue] (p30) to [out=120,in=240, looseness=1](p32);
        \draw[draw=CornflowerBlue] (p01) to [out=120,in=240, looseness=1](p03);
        \draw[draw=CornflowerBlue] (p11) to [out=120,in=240, looseness=1](p13);
        \draw[draw=CornflowerBlue] (p21) to [out=120,in=240, looseness=1](p23);
        \draw[draw=CornflowerBlue] (p31) to [out=120,in=240, looseness=1](p33);
        
        \draw[draw=CornflowerBlue] (p00) to [out=30,in=150, looseness=1](p20);
        \draw[draw=CornflowerBlue] (p01) to [out=30,in=150, looseness=1](p21);
        \draw[draw=CornflowerBlue] (p02) to [out=30,in=150, looseness=1](p22);
        \draw[draw=CornflowerBlue] (p03) to [out=30,in=150, looseness=1](p23);
        \draw[draw=CornflowerBlue] (p10) to [out=30,in=150, looseness=1](p30);
        \draw[draw=CornflowerBlue] (p11) to [out=30,in=150, looseness=1](p31);
        \draw[draw=CornflowerBlue] (p12) to [out=30,in=150, looseness=1](p32);
        \draw[draw=CornflowerBlue] (p13) to [out=30,in=150, looseness=1](p33);
        
    \end{tiny}
\end{tikzpicture}
        \caption{Mass-spring fabric model with particles and damped springs. Red, green, and blue links denote tensile, shear, and bending springs respectively. }
        \label{fig:massSpringFigure}
    \end{subfigure}
    \hfill
    \begin{subfigure}[t]{0.68\textwidth}
        \centering
        \begin{tikzpicture}
    \begin{scriptsize}
        \coordinate (center) at (0,0);
        \def\radius{1.1cm}
        \def\sep{1.4cm}
        
        \filldraw[fill=black!10, draw=black!80, thick] (0:\radius) arc (0:180:\radius);
        
        \foreach \angle in {0, 15, ..., 180}
        {
            \coordinate (P) at (\angle:\radius);
            
            \coordinate (N) at (\angle:\radius + 0.5*\radius);
            
            \draw[red, thin, ->] (P) -- (N);
            
        }
        
        \node[inner sep=0mm, label={above:Tool}] at (0, 0) {};
        
        \node[inner sep=0, label={[align=left]right:Surface \\normal}] at (60:\radius + 0.5*\radius) {};
        

        \node[circle, draw=black, inner sep=0.4mm, fill=black] (c1) at (-3*\sep, 0.1*\radius) {};
        \node[circle, draw=black, inner sep=0.4mm, fill=black] (c2) at (-2*\sep, 0.1*\radius) {};
        \node[circle, draw=black, inner sep=0.4mm, fill=black] (c3) at (-1*\sep, 0.5*\radius) {};
        \node[circle, draw=black, inner sep=0.4mm, fill=black] (c4) at (0*\sep, 0.7*\radius) {};
        \node[circle, draw=black, inner sep=0.4mm, fill=black] (c5) at (1*\sep, 0.5*\radius) {};
        \node[circle, draw=black, inner sep=0.4mm, fill=black] (c6) at (2*\sep, 0.1*\radius) {};
        \node[circle, draw=black, inner sep=0.4mm, fill=black] (c7) at (3*\sep, 0.1*\radius) {};
        \draw[black, very thick, smooth, tension=0.6] plot [smooth] coordinates {(c1) (c2) (c3) (c4) (c5) (c6) (c7)};
       
        \node[inner sep=0.5mm, label={[xshift=-5pt]above right:Carbon fibre}] at (2.1*\sep, 0.1*\radius) {};
        
        \draw[draw=black!60, thick, decoration={aspect=0.3, segment length=1.1mm, amplitude=1.2mm, coil}, decorate] (0, 0.7*\radius) -- (0, \radius);
        \node[draw=none, fill=none, inner sep=0pt, label={[yshift=-1pt]below:$\x_i$}] at (0, 0.7*\radius) {};
        
        \node[inner sep=0.0mm, label={left:$\boldsymbol{\uparrow}$}] at (0.1, 0.82*\radius) {};

    \end{scriptsize}
\end{tikzpicture}
        \caption{Illustration of the collision model. The carbon fibre is illustrated by the black line with nodes representing the mass-spring particles. The grey hemisphere is the tool that is raised up into the carbon fibre. The red arrows describe the tools's surface normal vectors. The collision is modelled by a damped spring that pulls the particles out towards the tool's surface.}
        \label{fig:collisionResponse}
    \end{subfigure}
    \caption{Mass-Spring model}
\end{figure}
A sheet of carbon fibre is modelled with a mass-spring fabric model comprising a set of particles arranged over a two-dimensional grid and interconnected by springs modelling tensile, shear, and bending forces as illustrated in \figurename{} \ref{fig:massSpringFigure} \citep{provot1995deformation}. For a grid of $P$ particles, particle $i$ is assigned a position $\x_i = [x_i, y_i, z_i]^\top, ~ i = 1 \dots P$, and the positions of the set of particles is represented by the matrix $\x = [\x_1, \cdots, \x_P]^\top \in \mathbb{R}^{P \times 3}$. The particles move with velocity $\v=\nicefrac{d \x}{dt}$ and acceleration $\a=\nicefrac{d^2 \x}{dt^2}$, where $t$ denotes time. Each particle has mass $m_i$ and the mass of all particles can be represented by a diagonal matrix, $\m \in \mathbb{R}^{P \times P}$.

The forces acting on each particle include internal damped spring forces and external forces such as gravity and collision forces. Given a total force $\f(\x, \v, t) \in \mathbb{R}^{P \times 3}$, Newton's second law yields \citep{stuyck2022cloth}
\begin{align}
    \label{eq:ode}
    \m \frac{d^2 \x}{d t^2} - \f(\x, \v, t) = 0.
\end{align}
This is system of $P$ coupled Oridnary Differential Equations (ODEs) linked via the spring forces.

The \textbf{damped spring forces} $\f^s$ model tensile, shear, and bending forces. Let $\mathcal{S}_i$ denote the set of particle indexes to which particle $i$ is connected via springs. Assume the spring between particle $i$ located at $\x_i$ and particle $j$ located at $\x_j$ has a spring constant $k_{ij}$ and natural spring length $l_{ij}$. Furthermore, to simulate  dissipation of mechanical energy in the fabric, the spring forces are damped with a viscous damping coefficient $\mu$. The total damped spring force $\f^s_i \in \mathbb{R}^{1 \times 3}$ due to the set of springs acting on particle $i$ is then \cite{stuyck2022cloth,provot1995deformation}
\begin{align}
    \f_i^s = \sum_{j\in\mathcal S_i} k_{ij} \left( \|\x_j-\x_i\|-l_{ij} \right) \frac{\x_j-\x_i}{\|\x_j-\x_i\|} -\mu\v_i.
\end{align}

\textbf{External forces} include \textbf{gravity} ($\f^g_i {=} m_i \g, ~\g{=}[0,0,-9.81m/s^2]^\top$) and \textbf{collision forces} $\f^e$ between the tool and the carbon fibre during the forming process, where the tool is pushed up into the carbon fibre. Modelling the collisions requires two steps: (i) collision detection, and (ii) collision response. 

\textbf{Collision detection} is performed using the signed distance function of the tool surface, which provides the orthogonal distance from any point in space to the tool surface. Let $\Omega$ denote the 3D space occupied by the tool and let $d(\x_i)$ denote the orthogonal Euclidean distance from point $\x_i$ to the tool surface $\partial \Omega$. We define the indicator function $\mathds{1}_{\Omega}(\x_i) = 1$ if $\x_i \in \Omega$ and is 0 otherwise. The signed distance function is thus $\phi(\x_i) = \left(1 - 2 \mathds{1}_{\Omega}(\x_i)\right) d(\x_i)$ \citep{osher2006level} such that a collision is detected when $\phi(\x_i) = 0$ and tool surface penetration is detected when $\phi(\x_i) < 0$.

The \textbf{collision response} is modelled by an inelastic collision via a damped spring force that repels colliding particles from the tool surface as illustrated in \figurename{} \ref{fig:collisionResponse}. On collision, a spring with a zero natural spring length is instantiated to introduce a force in the direction of the tool surface normal to repel the particle from penetrating tool. Given a collision spring constant $k_\Omega$, the collision damping coefficient $\mu_\Omega$, and the tool's unit surface normal vector $\hat{\n}_{\x_i} = \nabla \phi(\x_i)$ \citep{osher2006level}, the force $\f^e_i \in \mathbb{R}^{1 \times 3}$ corresponding to particle $i$ is given by
%
\begin{align}
    \f^e_i = \mathds{1}_{\Omega}(\x_i) 
    \left( 
    k_\Omega d(\x_i)\hat{\n}_{\x_i} - \mu_\Omega \v_i 
    \right).
\end{align}
Note that this collision model allows the fabric to penetrate the tool, however the penetration is negligible with a sufficiently large spring constant $k_\Omega$ and damping coefficient $\mu_\Omega$.

\subsection{Mass-Spring Physics Informed Neural Network}


A PINN is constructed with the "resiliant" neural network architecture \cite{wang2021understanding} that takes $t$ as an input and estimates the particle positions $\hat{\x} \approx \x$. Let $\psi(t; \thetabf)$ denote the neural network parametrised by $\thetabf$. A hard boundary condition for the initial state $\x_\text{init} \in \mathbb{R}^{P \times 3}$ at $t=0$ is incorporated such that
\begin{align}
    \hat{\x} = \psi(t;\thetabf) t + \x_\text{init}.
\end{align}
The derivatives $\hat{\v}{=}\nicefrac{d \hat{\x}}{dt}$ and $\hat{\a}{=}\nicefrac{d^2 \hat{\x}}{dt^2}$ are computed with autograd and combined to form (\ref{eq:ode}). 

The PINN loss function includes a physics loss which is the residual of (\ref{eq:ode}), a Neumann boundary condition loss for the initial velocity $\v_{\text{init}}$, and a data assimilation loss. In each training epoch, the physics loss has a dataset of $B$ randomly sampled "collocation points" \cite{raissi2019physics} over time, the velocity loss uses the collocation point $t=0$, and the assimilation loss has a dataset of $N$ fabric markers that were sampled over $M$ time-steps with $NM$ corresponding collocation points. The loss function with the physics, boundary condition, and assimilation loss terms is given by
\begin{align}
    %
    {\footnotesize
    \mathcal{L}(\thetabf) = 
    \frac{1}{PB} \sum_{k=1}^B \sum_{i=1}^P \lVert m_i \hat{\a}_i^{(k)} {-} \f_i^{(k)}(\hat{\x},\hat{\v},t) \rVert^2
    {+} 
    \lambda_b \frac{1}{P} \sum_{i=1}^P \lVert \hat{\v}_{0,i} {-} \v_{\text{init},i} \rVert^2
    {+}
    \lambda_a \frac{1}{NM} \sum_{k=1}^M \sum_{j=1}^N \lVert \x_j^{(k)} {-} \hat{\x}_j^{(k)} \rVert^2
    }
\end{align}
where $\hat{\v}_0$ is the prediction of $\v$ at $t=0$, $\lambda_b$ and $\lambda_a$ are loss term weights for the boundary condition and data assimilation loss terms respectively, and ${(k)}$ indexes dataset samples or their associated predictions.
PDE residuals enforce physical consistency, and data assimilation loss reduces the reality gap.
The PINN can be trained with an optimiser such as ADAM to find $\thetabf^* = \arg\!\min_\theta \mathcal{L}(\thetabf)$.

\section{Methods}

We employ a $228 {\times} 228$mm a fabric which contains a set of $N{=}225$ red markers placed on the fabric in a $15 {\times} 15$ grid. The fabric is fixed at its four corners and allowed to hang in its equilibrium position. A 45mm-radius hemisphere is raised up into the fabric forcing it to deform around the hemisphere. A Zivid LR110 3D camera tracks the red markers on the fabric over time as the fabric deforms. A total of $M{=}14$ observation time-steps are recorded over 6.5 seconds to yield the data assimilation dataset.

We consider the PINN with data assimilation and a traditional numerical model in the form of an explicit solver based on the forward Euler method \cite{stuyck2022cloth}. We refer to the PINN with data assimilation as "PINN-DA" and the numerical model as "Euler". Results of a PINN \textit{without} data assimilation are not included as they closely match the results of the Euler solver.

The fabric model mesh is constructed with a $39\times39$ grid, and the particles on the corners are fixed by excluding them from any position updates via a masking. The initial equilibrium state defines $\x_\text{init}$ and $\v_\text{init}$. The PDE parameters are calibrated either manually or using a gradient descent optimisation approach on the Euler method with the initial state data (see Appendix \ref{sec:pdeParameterEstimation}). The PINN-DA is trained using ADAM with a learning rate of 0.001 and the Euler method's time step is set to 5ms.

Two studies are performed: (i) a \textbf{state estimation study} where a ten-fold cross-validation is used with a random selection of 22 of the 225 markers held-out from assimilation for testing in each fold; and (ii) an \textbf{observation sparsity study} where the number of assimilated markers is increased from 0 to 200 in increments of 20 while maintaining a fixed held-out test set of 22 markers. In both studies, the error is the Euclidean distance between measured and predicted held-out marker locations.
\section{Results and Discussion}

\begin{figure}[!t]
    \centering
    \begin{subfigure}[t]{0.60\textwidth}
        \centering
        \includegraphics[width=\linewidth]{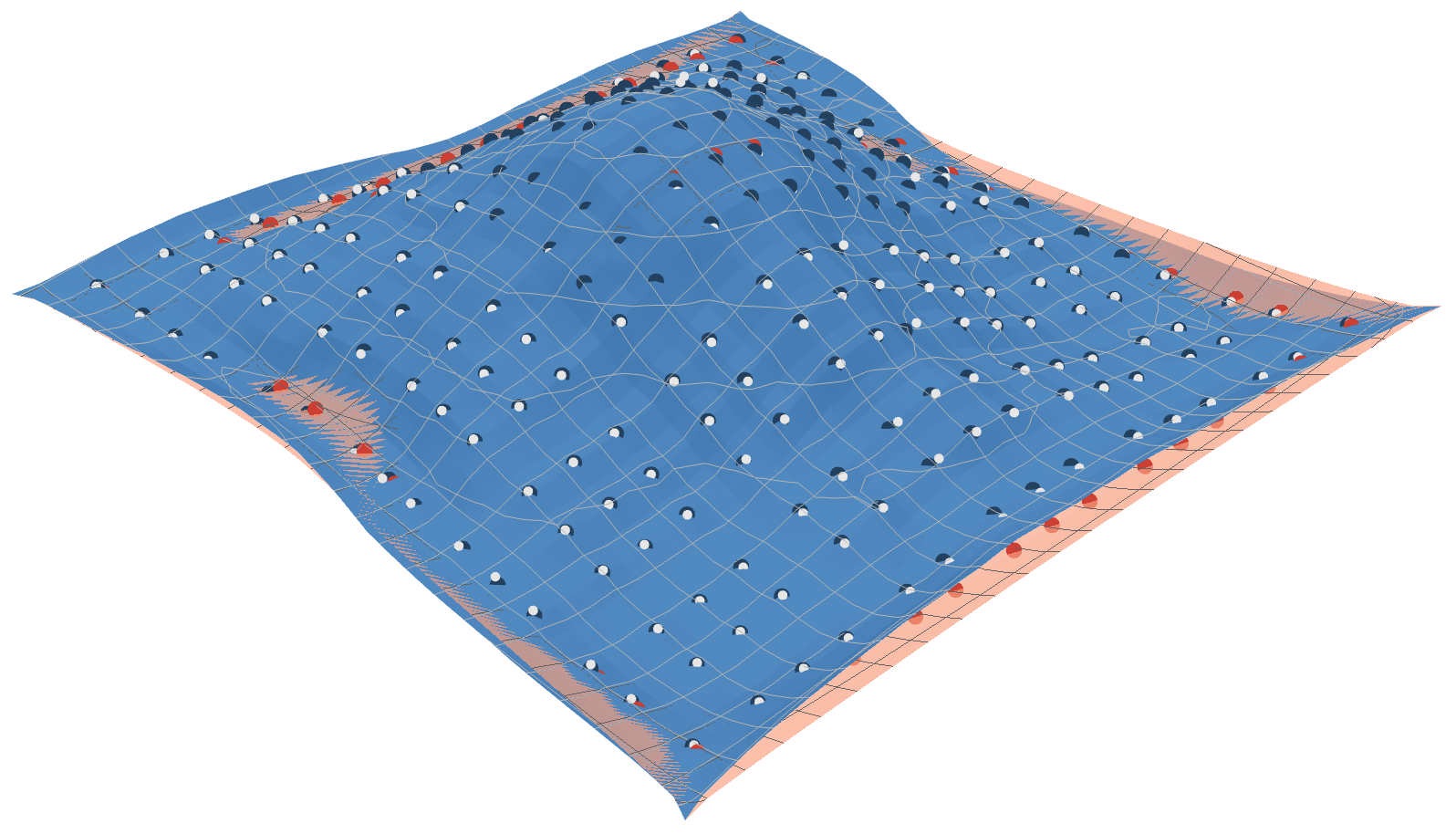}
        \caption{PINN vs Euler prediction of the carbon-fibre final state. The blue fabric and blue markers illustrate the PINN's prediction, the red fabric and red markers illustrate the Euler method prediction, and the white markers indicate the true locations of the markers.}
        \label{fig:pinnVsEulerPlot}
    \end{subfigure}
    \hfill
    \begin{subfigure}[t]{0.38\textwidth}
        \centering
        \includegraphics[width=\linewidth]{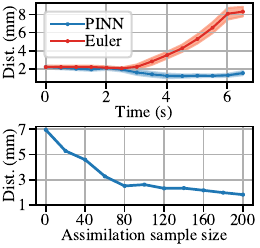}
        \caption{Average distance (error) between measured and predicted marker positions. \textbf{Top}: Mean (line) $\pm$ std dev (shaded) across cross-validation folds. \textbf{Bottom}: final-state error vs. assimilation dataset size.}
        \label{fig:resultsPlot}
    \end{subfigure}
    \caption{Results}
\end{figure}

For the \textbf{state estimation study}, the mean and standard deviation over cross-validation folds for PINN-DA and the Euler method are plotted in the top panel of Figure \ref{fig:resultsPlot}. Both PINN-DA and the Euler method start in the initial condition with an average error of 2.19 mm. As the tool is raised into the fabric, the Euler method's accuracy decreases reaching average distance of 8.31 mm from the measured points in the final state. In comparison, the PINN-DA achieves an average distance of 1.53 mm in the final state, yielding an 81.6\% reduction in error. The final state predicted by PINN-DA and Euler methods are illustrated in \figurename{} \ref{fig:pinnVsEulerPlot}. The Euler method's predicted fabric appears to hang below PINN-DA's predicted fabric along the front-right edge and it is raised above the PINN-DA's predicted fabric along the remaining edges. This could indicate an under-estimation of the tool's friction coefficient where the fabric slid over the tool more in the Euler prediction.

For the \textbf{observation sparsity study}, the average distance between the prediction and test dataset markers are plotted in the bottom panel of
\figurename{} \ref{fig:resultsPlot}. The accuracy of the PINN-DA increases with the increasing assimilation dataset size. Preliminary experiments with an Extended Kalman Filter (EKF) based on the same mass-spring model experienced numerical divergence under the sparse observation conditions yielding meaningless results. In contrast, PINN-DA remained stable across all evaluated observation densities and still provided a 24\% reduction in error with as few as 20 observations. Finally, the curve has an elbow around 80 samples, indicating a critical point of diminishing returns for adding new markers. 

Limitations of the approach include 30-minute GPU training times that hinder real-time use, and the results are specific the fabric, tool geometry, and forming sequence considered. Furthermore, fabric dynamics are challenging to model due to stiff differential equations arising from interactions across multiple scales (e.g., large spring stiffnesses acting on small masses). Stiff differential equations lead to instability in explicit numerical solvers and ill-conditioned optimisation landscapes for PINNs. Small time steps were required for the Euler method and time-domain decomposition \cite{krishnapriyan2021characterizing} was necessary for the PINN \textit{without} data assimilation. In contrast, PINN-DA remained stable without domain decomposition, where assimilated observations provided additional constraints to guide optimisation towards physically consistent trajectories. 

\section{Conclusion}

Accurate state estimation is required for reliable decision-making in physical environments. We demonstrated that physics-informed data assimilation can improve the recoverability of deformable-system states in the presence of contact interactions, model uncertainty, and partial observability. The approach even remained accurate under severe measurement sparsity, highlighting the value of combining sparse observations with physics-informed machine learning models for state estimation. This capability has potential applications in digital twins, process monitoring, and future closed-loop control of deformable composite manufacturing.

\bibliographystyle{unsrtnat} 
\bibliography{Bibliography}

\newpage
\appendix
\section{PDE Parameter Estimation}
\label{sec:pdeParameterEstimation}

The PDE parameters include the particle masses, the spring constants, the natural spring lengths, and the damping coefficients. The particles, springs, and dampeners in the mass spring model approximate the fabric behaviour but they do not exist in the physical fabric. As such, their values do not correspond to any actual physical properties in the material \cite{stuyck2022cloth} and they are chosen such that model dynamics match the physical dynamics.


The \textbf{particle mass} is computed by measuring the total mass of the fabric $m_\text{fabric}$ and dividing it by the number of particles $P$. That is
\begin{align}
    m_i 
    = m_\text{fabric} / P
\end{align}


The \textbf{damping coefficient} values define how fast the fabric settles to an equilibrium state. Carbon fibre generally tends to behave as an over-damped system where the fabric settles slowly to the equilibrium state without any oscillation. An over-damped system occurs when the damping ratio is
\begin{align}
    \zeta = \frac{\mu}{2 \sqrt{mk}} > 1
\end{align}
%


The \textbf{natural spring length} of the tensile, shear, and bending springs are set according to the size of the particle mesh when the fabric is flat. Suppose the particles are equally spaced and separated by a distance of $\Delta x$ mm. The tensile spring natural lengths are set to $\Delta x$ mm, the shear spring natural lengths are set to $\sqrt{2} \Delta x$ mm, and the spring spring natural lengths are set to $2 \Delta x$ mm. 


The \textbf{spring constants} for the tensile, shear, and bend spring constants are determined using a gradient descent optimisation procedure. If the same spring constant for each spring type is used across all particles, only three spring constants are required to be determined: $k_\text{tensile}$, $k_\text{shear}$, and $k_\text{bend}$. The aim is to find these spring constants such that modelled fabric matches the actual fabric in its equilibrium position under gravity as it hangs from its four corners. In each iteration of the optimisation algorithm the fabric is simulated to reach its equilibrium condition from its natural flat configuration. The spring constants are then updated to minimise the average distance between the predicted and true equilibrium condition marker positions. Owing to its computational efficiency, optimisation is performed using the Forward Euler method with the mass-spring model implemented in PyTorch. 


The \textbf{collision parameters} include $k_\Omega$, $l_\Omega$, and $\mu_\Omega$. These parameters have no physical meaning and are calibrated manually to ensure simulation stability and reduced unnatural effects. A high spring constant $k_\Omega$ reduces the amount of penetration, but can lead to instability when if its value is significantly higher than the fabric spring constants. The damping factor $\mu_\Omega$ is selected to ensure a over-damped system to prevent the fabric bouncing off the tool as it collides.


The PDE final parameter values used for both PINN-DA and the Euler method are provided in the following table:
\begin{table}[!h]
    \centering
    \caption{PDE parameter values}
    \begin{scriptsize}
        \begin{tabular}{l l l l l l l l l l l}
            \toprule
            Parameter
            & $k_\text{tensile}$
            & $k_\text{shear}$
            & $k_\text{bend}$
            & $l_\text{tensile}$
            & $l_\text{shear}$
            & $l_\text{bend}$
            & $\mu$
            & $k_\Omega$
            & $l_\Omega$
            & $\mu_\Omega$  
            \\
            \midrule
            \\
            Value 
            & 27.33
            & 0.66
            & 34.33
            & 6 mm
            & 8.49 mm
            & 12 mm
            & 0.003
            & 100
            & 0 mm
            & 0.1 
            \\
            \bottomrule
        \end{tabular}
    \end{scriptsize}
\end{table}


\end{document}